\documentclass[11pt,letterpaper]{article}
\usepackage[T1]{fontenc}
\usepackage[utf8]{inputenc}
\usepackage{newpxtext,newpxmath}
\usepackage[scale=0.97]{sourcesanspro}
\usepackage[margin=0.95in]{geometry}
\usepackage{microtype}
\usepackage{graphicx}
\usepackage{amsmath}
\usepackage{caption}
\usepackage{cite}
\usepackage{placeins}
\usepackage{titlesec}
\usepackage[hidelinks]{hyperref}
\hypersetup{pdftitle={Physiological world models need an explicit model of observation},pdfauthor={Nicholas Konz, Geffen Cooper, Jie Peng, Tianlong Chen, Radu Marculescu}}
\titleformat{\section}{\raggedright\large\sffamily\bfseries}{}{0pt}{}
\titleformat{\subsection}{\raggedright\normalsize\sffamily\bfseries}{}{0pt}{}
\titlespacing*{\section}{0pt}{16pt plus 2pt}{4pt}
\titlespacing*{\subsection}{0pt}{12pt plus 2pt}{3pt}
\DeclareCaptionLabelSeparator{bar}{ \textbar\ }
\begin{document}
\begin{flushleft}
{\small\sffamily\bfseries\MakeUppercase{Perspective}\par}
\vspace{7pt}
{\fontsize{25}{29}\selectfont\sffamily\bfseries Physiological world models need\newline an explicit model of observation\par}
\vspace{11pt}
{\large\sffamily Nicholas Konz\textsuperscript{1*}, Geffen Cooper\textsuperscript{2}, Jie Peng\textsuperscript{3}, Tianlong Chen\textsuperscript{1,3\textdagger}, Radu Marculescu\textsuperscript{2\textdagger}\par}
\vspace{7pt}
{\small\sffamily
\textsuperscript{1}Department of Computer Science, University of North Carolina at Chapel Hill, Chapel Hill, NC, USA.\\
\textsuperscript{2}Department of Electrical and Computer Engineering, The University of Texas at Austin, Austin, TX, USA.\\
\textsuperscript{3}Foci Labs, Durham, NC, USA.\par
\textsuperscript{\textdagger}These authors jointly supervised this work.\\
\textsuperscript{*}Correspondence: \href{mailto:nickk124@cs.unc.edu}{nickk124@cs.unc.edu}\par}
\end{flushleft}
\vspace{-4pt}\noindent\rule{\linewidth}{0.45pt}\par
\section*{Abstract}

Physiological world models (PWMs) represent a person's evolving internal physiological state from incomplete measurements. By predicting how variables such as blood pressure, heart rate, or glucose evolve between observations and respond to treatments, behavioral changes, or environmental exposures, PWMs could anticipate clinically significant physiological changes. Yet, clinical decisions, sensor conditions, and resource constraints also shape which measurements are obtained, when, and how reliably they reflect the underlying state. PWMs must therefore couple a \emph{transition model} of physiological dynamics with an \emph{observation model} of measurement acquisition, availability, and quality. Jointly modeling these components can improve state estimation during measurement gaps, improve prediction reliability under changing acquisition conditions, and guide the allocation of limited sensing resources. Evaluating these capabilities requires distinguishing acquisition, inference, and response errors that simple agreement with recorded measurements can obscure. Ultimately, we envision PWMs informing both measurement and treatment decisions to \emph{anticipate} physiological changes and \emph{improve} health outcomes.

\section{Physiological world models and their scope}

Physiological machine learning has progressed from recognizing patterns in short signal windows \cite{ref01,ref02,ref03} to learning general physiological state representations that can be reused across tasks and devices \cite{ref04,ref05}. Models can now identify cardiac rhythms from electrocardiogram recordings \cite{ref01,ref06}, infer activity and sleep from physiological signals \cite{ref02,ref04,ref05,ref07}, forecast clinical outcomes from electronic health records \cite{ref08,ref09,ref10,ref11}, and perform many other tasks. These advances are all different facets of a broader goal: \emph{maintaining a predictive representation of a person's evolving physiological state}, including states between observations and under different treatments, behaviors, and environmental conditions. For example, a patient's cardiovascular state may change between two recorded blood-pressure values, and predicting the next available measurement alone does not establish how that patient's state evolved in the intervening period. By modeling such state trajectories and their responses to different actions, physiological world models can help anticipate clinically significant changes and compare the outcomes of possible courses of action. With sufficient validation, these predictions could eventually identify those interventions that steer physiological trajectories toward the most desired outcomes.

Inspired by predictive world models in control \cite{ref12,ref13,ref14,ref15,ref16}, we define a \emph{physiological world model} (PWM) as a model that\textbf{ (1) }maintains an estimate of a person's underlying physiological state, \textbf{(2) }predicts how that state evolves under relevant events, actions, and environmental conditions, and \textbf{(3) }represents uncertainty about these estimates and predictions. Prior physiological modeling has supported treatment prediction and control in specific settings, including glucose--insulin regulation, anesthetic drug infusion, and cardiac digital twins \cite{ref17,ref18,ref19,ref20,ref21,ref22,ref23,ref24}. Recent studies have also explored digital-twin-assisted insulin delivery \cite{ref25} and learned drug-response trajectories \cite{ref26}. Newer approaches extend physiological world modeling to broader data and tasks. For example, NormWear-2 learns latent dynamics from multivariate physiological signals and clinical intervention variables, emphasizing multiscale forecasting and adaptation to changing physiological dynamics \cite{ref27}. HealthFormer models longitudinal trajectories across diverse modalities, including blood biomarkers, glucose measurements, wearable signals, sleep and behavioral data, supporting multimodal forecasting and intervention-conditioned predictions \cite{ref28}. A recent perspective further advances this direction by proposing an event-conditioned physiological world-modeling framework, quality-scored transition records, and protocols for data collection and validation \cite{ref29}. Although these studies advance physiological world modeling, it is unclear whether inferred dynamics remain reliable when monitoring decisions, sensing conditions, or resource constraints change the available evidence. Such changes can affect the recorded measurements without corresponding changes in physiology, motivating an explicit observation model alongside the transition model.

Several related lines of research address different aspects of this limitation. Wearable foundation models learn transferable representations of physiological signals, including across missing modalities \cite{ref04,ref30}. Methods for irregularly sampled time series accommodate asynchronous observations \cite{ref31,ref32,ref33,ref34,ref35,ref36}, while research on informative missingness and joint models of clinical visit times addresses how measurement schedules depend on patient condition and care \cite{ref37,ref38,ref39,ref40,ref41}. Active sensing methods further provide approaches for selecting informative measurements under acquisition constraints \cite{ref42,ref43,ref44,ref45}.  These advances provide complementary methodological foundations for modeling physiological dynamics under incomplete and selectively acquired observations \cite{ref46,ref47}, but the challenge remains to integrate them into a unified framework.

\begin{figure}[!htb]

\centering

\includegraphics[width=\linewidth]{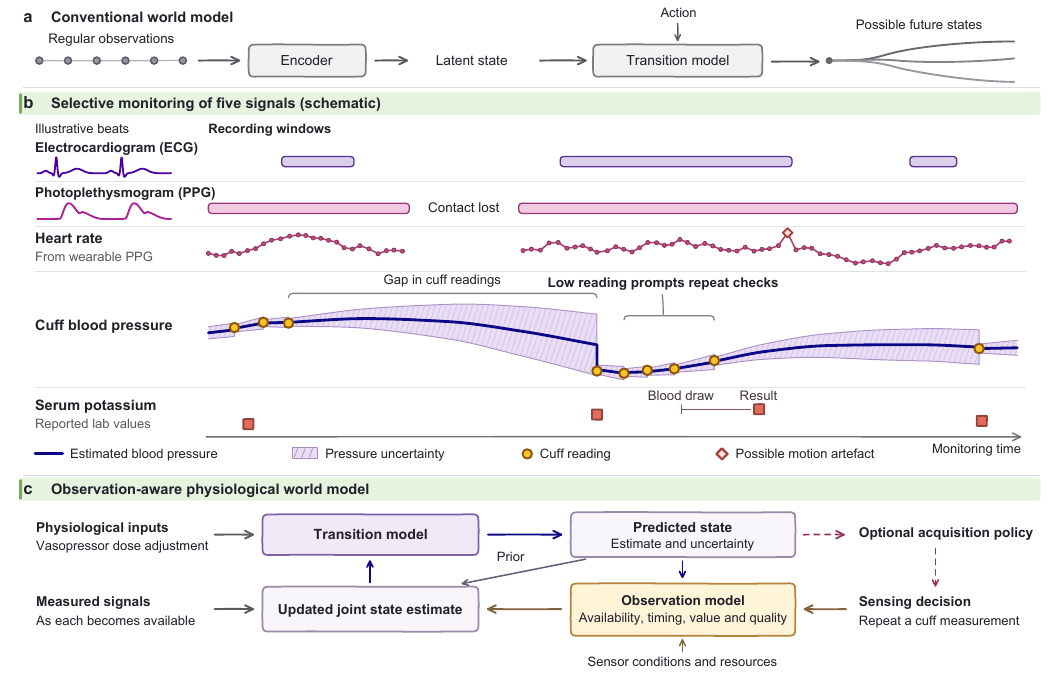}

\caption{\textbf{Selective physiological monitoring and observation-aware world models.} \textbf{(a)} An illustrative conventional world model (e.g., in gaming) uses regularly spaced observations to estimate a latent state and predict possible future states following an action. \textbf{(b)} Five physiological signals show different observation patterns: intermittent electrocardiogram (ECG) recording windows, photoplethysmogram (PPG) contact loss, gaps and a possible motion artifact in PPG-derived heart rate, intermittent cuff blood-pressure readings, and serum potassium values reported after a delay between blood draw and laboratory result. The continuous blood-pressure curve and hatched band represent an estimated trajectory and its uncertainty, not measured ground truth; uncertainty widens across the gap in cuff readings (yellow circles) and narrows when a low reading prompts repeat checks. \textbf{(c)} An observation-aware physiological world model combines a transition model of state evolution under physiological inputs with an observation model of measurement availability, timing, values, and quality given sensing decisions, sensor conditions, and resources. The predicted state provides a prior that, together with newly available measurements and the observation model, produces an updated physiological state estimate for subsequent predictions. The illustrated optional acquisition policy uses predicted state and uncertainty to guide further sensing.}

\label{fig:1}

\end{figure}

We argue that PWMs should fully couple physiological state transitions with an explicit model of how observations are acquired (Fig.~\ref{fig:1}). Rather than treating measurement timestamps and missingness solely as model inputs, this approach should explicitly represent the observation process, making assumptions about data acquisition and reliability explicit and testable under changes in monitoring practices or sensing conditions. By distinguishing changes in underlying physiology from changes in measurement availability and reliability, PWMs could better anticipate clinically important events and support more informed monitoring and treatment decisions. \textbf{Achieving this reliability, however, requires reconsidering several assumptions of conventional world models.}

\FloatBarrier
\section{Why conventional world-model assumptions are insufficient for physiology}

World models used in games and control theory often learn to predict how an environment evolves through an interaction loop in which an agent selects actions and receives observations on a relatively regular schedule \cite{ref12,ref13,ref14,ref15,ref16}. However, such regular observation cannot be assumed in physiology: for example, heart rate can be monitored frequently using wearable or bedside sensors, whereas measuring blood electrolyte levels requires blood sampling and laboratory analysis. This is just one type of complication that arises when applying world-model methods to physiology, where more broadly, four general challenges arise: \textbf{(1) selective measurement acquisition}, \textbf{(2) measurement reliability}, \textbf{(3) intermittent sensor availability}, and \textbf{(4) differing physiological dynamics across timescales and individuals}. We propose that addressing these challenges requires both modeling \emph{how physiological states evolve} and modeling \emph{how the observations used to infer those states become available}.

\textbf{(1) Selective measurement acquisition.} The timing of physiological measurements commonly depends on the patient's condition and resulting clinical care decisions (Fig.~\ref{fig:1}b). Consider a patient receiving a vasopressor in intensive care, whose blood pressure is recorded intermittently as the infusion rate is adjusted. If a measurement reveals low blood pressure, clinicians may increase the vasopressor dose and obtain more frequent readings, so subsequent observations reflect both the patient's physiological response and decisions about treatment and monitoring. However, a naive PWM may accurately predict the next recorded blood pressure value by learning these patterns, yet fail to estimate how the patient's cardiovascular state evolved between measurements or how it would respond to a different infusion rate. In other words, treatment decisions, which change the patient's physiological trajectory, are erroneously conflated with monitoring decisions, which determine when and which parts of that trajectory are observed.

The dependence of measurement acquisition on patient condition is also evident in routine clinical records. In one electronic-health-record analysis, the timing of laboratory tests was more informative than their measured values for predicting three-year survival for 118 of 174 tests \cite{ref39}. Such measurement patterns can provide useful predictive information, but they also reflect clinical practices that may vary across settings or change over time \cite{ref40,ref48,ref49,ref50}. Partially observable models, which distinguish state transitions from observation likelihoods \cite{ref51}, offer a potential foundation for addressing this challenge, but this separation alone does not account for the decisions and constraints that determine the timing and selection of measurements. Consequently, accurate predictions from clinical records do not necessarily establish that a model has learned how a patient's physiology evolves, rather than how that patient is monitored.

\textbf{(2) Measurement reliability.} Beyond modeling \emph{when} measurements are available, PWMs must also account for \emph{how reliably} those measurements reflect the underlying physiological state. For example, an apparent increase in heart rate estimated from a wearable sensor may reflect a genuine cardiovascular response, motion artifacts, or poor sensor contact \cite{ref52,ref53,ref54}. Additional modalities, such as motion measurements or complementary physiological sensors, can help distinguish these explanations, although they may also introduce noise or share artifacts. These ambiguities make measurement quality an essential consideration for modeling observations, rather than just an objective of signal preprocessing.

\textbf{(3) Intermittent sensor availability.} Inferring physiological state becomes even more challenging when measurements are also intermittently unavailable. Consider a batteryless wearable sensor that monitors a person's cardiovascular activity during daily life. Physical activity can change the underlying physiological state while simultaneously affecting sensor contact, signal quality, energy availability, and the transmission of measurements \cite{ref52,ref55,ref56,ref57}. As a result, periods of physiological change may coincide with unreliable or missing observations, making it difficult to infer the underlying trajectory from the recorded measurements alone.

\begin{figure}[!htbp]

\centering

\includegraphics[width=\linewidth]{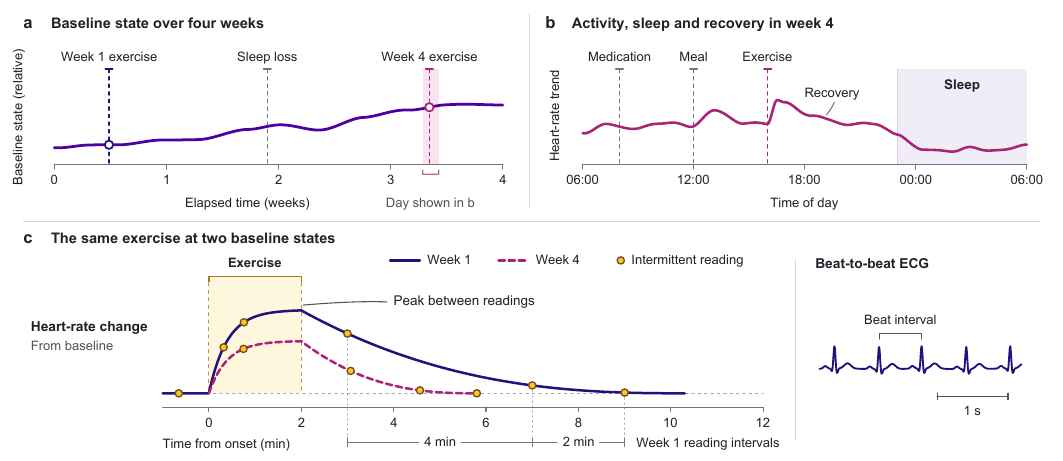}

\caption{\textbf{Interacting timescales of physiological dynamics.} (a) A conceptual physiological baseline changes over four weeks, with exercise and sleep loss indicated as events; the relative baseline is a schematic state rather than a directly measured variable. (b) A selected day in Week 4 shows a hypothetical heart-rate trend across medication, a meal, exercise, recovery, and sleep. (c) The same exercise produces different illustrative heart-rate responses $a_t$ the Week 1 and Week 4 baseline states. Yellow circles denote unevenly spaced readings (including the 4-min and 2-min post-exercise intervals marked for Week 1), which miss the peak response between readings. The ECG inset shows successive cardiac beats and a marked beat interval, with a one-second scale bar. The traces are schematic and do not identify the physiological cause of the different exercise responses. Together, the panels show how slowly changing physiological state, short-term responses, and measurement timing affect the evidence available for state estimation.}

\label{fig:2}

\end{figure}

\textbf{(4) Physiological dynamics vary across timescales and individuals. }Physiological processes evolve over multiple timescales that may differ substantially from the frequency at which they are measured (Fig.~\ref{fig:2}). Heart rate, for example, can respond to physical exertion within seconds, while recovery and longer-term physiological adaptation unfold over hours to weeks, such that intermittent measurements may miss transient peak responses to exercise (Fig.~\ref{fig:2}c). Moreover, the magnitude and duration of such responses can differ across individuals and change within the same individual due to illness, treatment, or longer-term adaptation \cite{ref58,ref59}. PWMs must therefore capture physiological dynamics across timescales ranging from transient responses to longer-term adaptation, while recognizing that dynamics learned from a population, or even from an individual's own historical measurements, may no longer accurately predict that individual's responses.

Altogether, these complications illustrate why PWMs must evolve beyond simply predicting recorded measurements. They must maintain reliable estimates of evolving physiological states despite incomplete and uncertain observations, while predicting how those states respond to different actions and environmental conditions.

\section{Evaluating physiological world models beyond forecast accuracy}

The evaluation of PWMs must distinguish three sources of error: \textbf{acquisition error}, when relevant changes in physiological state are not captured because measurements are delayed or simply unavailable; \textbf{inference error}, when the model incorrectly estimates physiological state from available measurements; and \textbf{response error}, when the model predicts implausible physiological changes under altered actions or events. These errors require distinct forms of evaluation and may not always be separable without suitable reference data; in particular, predicting physiological responses to treatment decisions different from those observed requires additional evidence to support causal claims \cite{ref60,ref61}. In summary, these distinctions shift the focus of evaluation from accuracy on recorded measurements to \emph{reliable physiological state tracking and prediction} under changing actions and observation conditions.

\textbf{Acquisition error }characterizes limitations in tracking physiological changes attributable to the observation process itself (the measurement acquisition and availability mechanisms in Fig.~\ref{fig:1}c), including measurements that are delayed, unavailable, or insufficiently reliable. Unlike inference error, the acquisition error does not necessarily indicate that the model has incorrectly interpreted the available measurements. This distinction is important because improving the inference model may not compensate for missing or unreliable measurements, and obtaining additional evidence can be substantially more difficult for some physiological variables than others. For example, heart rate can often be monitored frequently using relatively low-cost wearable or bedside sensors, whereas measuring blood lactate or electrolyte concentrations generally requires blood sampling and clinical resources, resulting in more intermittent (sparse) observations. Even frequently sampled wearable signals can become unavailable or unreliable because of poor sensor contact, motion artifacts, or insufficient device power. A PWM evaluated only at recorded measurement times may therefore appear accurate, even when important physiological changes remain unresolved during periods with limited observations. The central questions are then \textbf{how reliably a PWM can track changes of the underlying physiological state during measurement gaps, and how that reliability depends on the availability and cost of additional measurements.}

\textbf{Inference error} concerns how accurately a PWM estimates the underlying physiological state from obtained measurements (the state-estimation update in Fig.~\ref{fig:1}c). For example, when a new blood-pressure reading becomes available after a period without measurements, the model must incorporate it alongside the patient's treatment history and other available signals to update its estimate of cardiovascular state. This update should account for the timing and reliability of the measurement, as well as uncertainty about the physiological states consistent with the available evidence. An inaccurate state estimate may arise because the model fails to extract information contained in the available measurements, or because those measurements are insufficient to determine the underlying physiological state. Distinguishing these explanations is essential for determining whether improved state estimation requires better inference methods or additional physiological measurements.

\textbf{Response error} concerns whether a PWM can reliably predict \emph{how physiological trajectories change} in response to different treatments, other actions, or events (the state-transition step in Fig.~\ref{fig:1}c). For example, a model may accurately predict a patient's blood pressure under an administered vasopressor dose, but this alone does not establish whether it can predict the physiological response to an increased or decreased dose. Indeed, a preliminary study of sepsis dynamics models found that incorporating information about administered fluids and vasopressors provided little improvement in predicting subsequent disease severity \cite{ref62}. Assessing response error therefore requires examining whether predicted physiological changes exhibit plausible direction, magnitude, and timing under specified actions, supported by appropriate independent evidence. Establishing credible \emph{action-conditioned predictions} is an important step toward using PWMs to compare possible treatment courses, although claims about the causal effects of alternative treatments require additional assumptions and validation \cite{ref60,ref61,ref63,ref64,ref65,ref66}.

In summary, \textbf{we argue that PWMs must be evaluated for each of }\textbf{\emph{acquisition}}\textbf{, }\textbf{\emph{inference}}\textbf{, and }\textbf{\emph{response}}\textbf{ errors, rather than relying solely on prediction accuracy at recorded observation times. }Otherwise, a model may appear reliable while missing important physiological changes during measurement gaps, incorrectly estimate states from available evidence, or predict implausible responses to alternative treatments. Distinguishing these errors can also guide model development by revealing more specific failure points as characterized by their different types.

\section{An observation-aware framework for physiological world models}

\begin{figure}[!htbp]

\centering

\includegraphics[width=\linewidth]{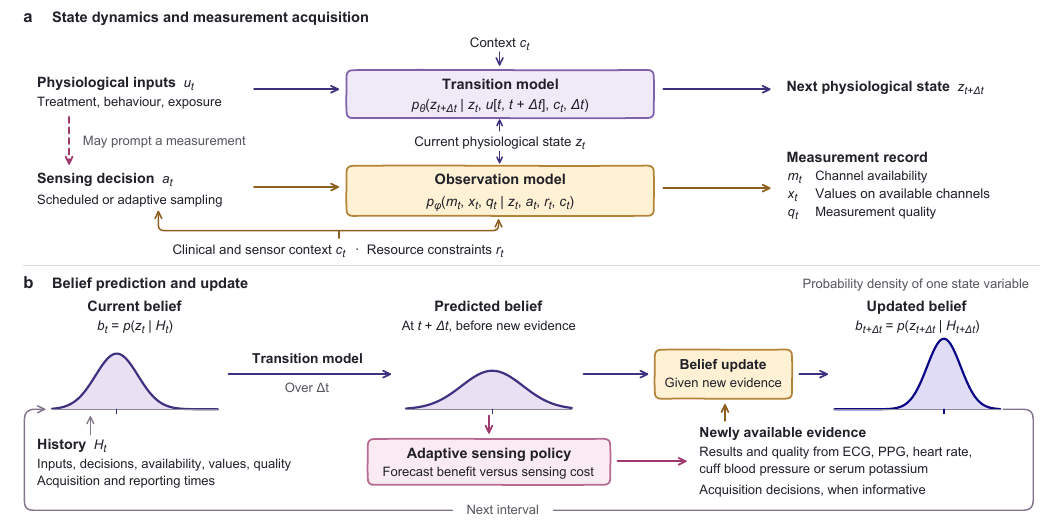}

\caption{\textbf{Coupling physiological state dynamics and measurement acquisition.} (a) At time $t$, the transition model predicts a distribution over the next latent physiological state $z_{t+\Delta t}$ from the current state $z_t$, physiological inputs $u_{[t,t+\Delta t]}$ (treatments, behavior, and exposures), context $c_t$, and elapsed time $\Delta t$. The observation model relates the latent state, sensing decision $a_t$, resource constraints $r_t$, and clinical and sensor context $c_t$ (which also shape $a_t$) to channel availability $m_t$, recorded values $x_t$, and quality $q_t$. Physiological inputs may also prompt sensing decisions. (b) The belief $b_t=p(z_t\mid H_t)$ represents uncertainty about physiological state given the recorded history $H_t$, including inputs, acquisition decisions, measurement availability, values, quality, and acquisition and reporting times. The transition model propagates the current belief to a predicted belief before measurement results arrive; newly available evidence then updates it through the observation model to $b_{t+\Delta t}=p(z_{t+\Delta t}\mid H_{t+\Delta t})$ for the next interval. The adaptive sensing policy shown weighs forecast benefit against sensing cost to guide the acquisition of further measurements; this model-guided sensing step is optional rather than required for observation-aware modeling. Probability densities schematically illustrate one state variable.}

\label{fig:3}

\end{figure}

We propose observation-aware PWMs that jointly represent two processes: \emph{how a person's underlying physiological state evolves over time}, and \emph{how measurements of that state become available}. The first component predicts physiological changes under relevant actions, events, and environmental conditions, while the second describes the acquisition, availability, and reliability of the measurements used to estimate those changes. Combined, these components allow the model to maintain an \emph{uncertain estimate of physiological state }(the belief state in Fig.~\ref{fig:3}), updating it as new evidence becomes available and predicting how that state evolves between observations.

More formally, let $z_t$ denote the \emph{latent or structured physiological state }at time $t$, which may represent, for instance, aspects of cardiovascular regulation governing blood pressure and its response to treatment. Let $u_t$ denote physiological inputs at time $t$, such as administered vasopressor doses, physical activity, or environmental exposures. A \emph{transition model} $p_\theta$ describes the distribution of possible future states after an elapsed interval $\Delta t$, written fully as $p_\theta(z_{t+\Delta t}\mid z_t,u_{[t,t+\Delta t]},c_t,\Delta t)$, where $u_{[t,t+\Delta t]}$ denotes the specified sequence of physiological inputs over the prediction interval, $c_t$ represents relevant physiological and sensing conditions at time $t$, and $\theta$ are the model's trainable parameters. A complementary \emph{observation model} $p_\phi$ (with parameters $\phi$\emph{) }describes which measurements become available, their observed values, and their quality, as $p_\phi(m_t,x_t,q_t\mid z_t,a_t,r_t,c_t)$. Here, $a_t$ denotes sensing or measurement-acquisition decisions, such as ordering additional blood-pressure measurements, and $r_t$ represents relevant resource constraints. The availability indicator $m_t$ identifies which measurements are available, $x_t$ represents their recorded values, and $q_t$ characterizes their quality/reliability through indicators such as signal quality, noise levels, or the presence of artifacts. Values in $x_t$ are observed only for measurements indicated as available by $m_t$.

Let $H_t$ denote the \emph{information }available to the model up to time $t$, including previously acquired measurements, their timestamps and quality, documented physiological inputs, and information about measurement acquisition and availability. When a measurement is acquired before its result becomes available (e.g., when a blood test result is reported an hour after blood sampling), the acquisition and reporting times should remain distinct in this history. The model maintains a \emph{belief distribution} $b_t=p(z_t\mid H_t)$, representing\emph{ uncertainty} about the underlying physiological state given the available evidence. This belief is propagated through the transition model between observations and updated when new evidence becomes available, including measurement results and, when informative, acquisition decisions. Note that updating the belief state with new measurements does not necessarily require changing the model itself; changes in sensor characteristics may instead require recalibrating the observation model, whereas sustained changes in physiological responses may require adapting the transition model.

Distinguishing physiological inputs from sensing decisions does not imply that these processes are independent. Measurement acquisition may follow fixed schedules or policies informed by previous measurements, clinical context, and resource constraints. When clinicians act on information absent from the model's recorded history, the decision to measure may itself provide evidence about physiological state before any result arrives. Conversely, newly acquired measurements may prompt changes in treatment or behavior that affect physiological dynamics. \textbf{PWMs should therefore account for both the information conveyed by sensing decisions and the physiological consequences of actions taken in response to measurements.}

\FloatBarrier
\section{A research agenda for physiological world models}

We propose four connected priorities for advancing PWMs: \textbf{(1)} developing predictive physiological state representations across modalities and timescales; \textbf{(2) }jointly learning physiological dynamics and observation processes governing measurement acquisition, availability, and reliability; \textbf{(3) }predicting physiological responses to treatments, behaviors, and environmental exposures and using these predictions to guide measurement acquisition; and \textbf{(4)} developing datasets and benchmarks that support the training and evaluation of observation-aware PWMs.

\subsection{Developing predictive physiological state representations across modalities and timescales}

A first methodological priority is to develop physiological state representations from measurements that differ in modality, sampling frequency, and availability, while preserving information needed to predict future physiological changes. One approach is to combine modality-specific encoders through a shared latent physiological state $z_t$, using cross-modal representation learning and prediction to learn from measurements $x_t$ with varying availability $m_t$ \cite{ref30,ref67}. However, integrating these measurements does not necessarily ensure that the resulting representation reflects the underlying physiology, as differences in sensor characteristics, measurement quality, or availability can also influence the inferred state. The challenge is therefore to learn representations that distinguish \emph{physiological changes} from \emph{changes in how physiology is observed}, so that estimated states remain informative across different sensing conditions.

These representations must also support consistent predictions of physiological state across wide-ranging time horizons. Because measurements may be separated by minutes, hours, or days (Fig.~\ref{fig:2}), the transition model $p_\theta$ must accommodate a wide range of prediction intervals $\Delta t$ rather than treating successive observations as equally spaced. For example, without intervening measurements and under the same physiological inputs, predicting the physiological state distribution directly ten minutes ahead should yield the same distribution as propagating the state distribution through two successive five-minute intervals. Continuous- and irregular-time state-space models provide a foundation for such state propagation \cite{ref31,ref32}, while multiscale dynamics and physiologically informed constraints can help capture physiological changes ranging from immediate responses to longer-term adaptation \cite{ref27,ref68}. Finally, representations must also capture how physiological responses to treatments and other inputs vary across individuals and over time within an individual. To this end, PWMs could learn shared population dynamics while using individual measurements to refine the belief state $b_t$ and, when sufficient evidence is available, adapt the transition model parameters $\theta$ to reflect how a person's physiological responses differ from population-level dynamics or change over time \cite{ref58,ref59,ref69}.

\subsection{Jointly learning physiological dynamics and observation processes}

Jointly training the transition and observation models requires learning from physiological measurements, their acquisition histories, and documented treatments, individual behaviors, and environmental exposures. The transition model $p_\theta$ can be trained by propagating state estimates conditioned on physiological inputs $u_t$ and predicting subsequent measurements through the observation model $p_\phi$. In tandem, the observation model can learn to predict measurement availability $m_t$ over time, recorded values $x_t$, and quality $q_t$ given the latent physiological state $z_t$, sensing decisions $a_t$, resource constraints $r_t$, and contextual conditions $c_t$. The two models could therefore be trained jointly through a shared physiological state representation by maximizing the likelihood of both recorded measurement values and their acquisition and reporting times (where recorded), allowing acquisition patterns to directly inform state estimation.

Separating the transition and observation models does not guarantee that physiological dynamics can be uniquely identified from selectively acquired measurements \cite{ref41,ref70,ref71}. For example, measurement availability $m_t$ can depend on both the physiological state $z_t$ and sensing decisions $a_t$, yet the former is not directly observed and the latter may be incompletely documented. To help distinguish physiological dynamics from acquisition mechanisms, PWMs could learn shared transition dynamics across datasets with comparable patient populations but different monitoring policies, while allowing the observation model to vary across settings. Additionally, independent physiological reference measurements (e.g., continuous arterial blood pressure alongside intermittent cuff measurements) and established physiological equations (e.g., describing glucose--insulin dynamics \cite{ref23}) could provide additional constraints on the learned dynamics.

\subsection{Predicting physiological responses and guiding measurement acquisition}

To compare alternative courses of action, PWMs must predict how physiological trajectories respond to the timing, duration, and magnitude of treatments, individual behaviors, and environmental exposures. Learning treatment responses from clinical records is particularly challenging because a patient's physiological state $z_t$ influences both treatment selection (a component of $u_t$) and subsequent physiological changes. Causal inference methods that account for patients' preceding measurements and treatment histories could help estimate the effects of alternative treatments, subject to appropriate causal assumptions and independent validation \cite{ref60,ref61,ref62,ref63,ref64,ref65,ref66,ref72}. The reliability of these predictions also depends on how accurately the current physiological state is known, the inherent variability of physiological responses, and the training evidence available for the inputs being considered. Distinguishing these sources of uncertainty is important for guiding measurement acquisition, since additional measurements may improve predictions by refining the current state estimate but cannot necessarily compensate for limited evidence about treatment effects.

PWMs should prioritize measurements that are expected to improve predictions of future physiological states, rather than simply reduce uncertainty about the current state. Value-of-information and active sensing methods could guide sensing decisions $a_t$ by estimating how prospective measurements would improve predictions from the current belief state $b_t$, subject to resource constraints $r_t$ and accounting for measurement reliability and reporting delays \cite{ref42,ref43,ref44,ref45,ref73}. For example, a batteryless wearable could use predicted heart-rate trajectories and expected signal quality to determine which sensors to sample, when to transmit measurements, and whether to conserve energy for a more informative measurement later \cite{ref55,ref56,ref57}.

\subsection{Developing datasets and benchmarks for physiological world models}

\begin{figure}[!htbp]

\centering

\includegraphics[width=\linewidth]{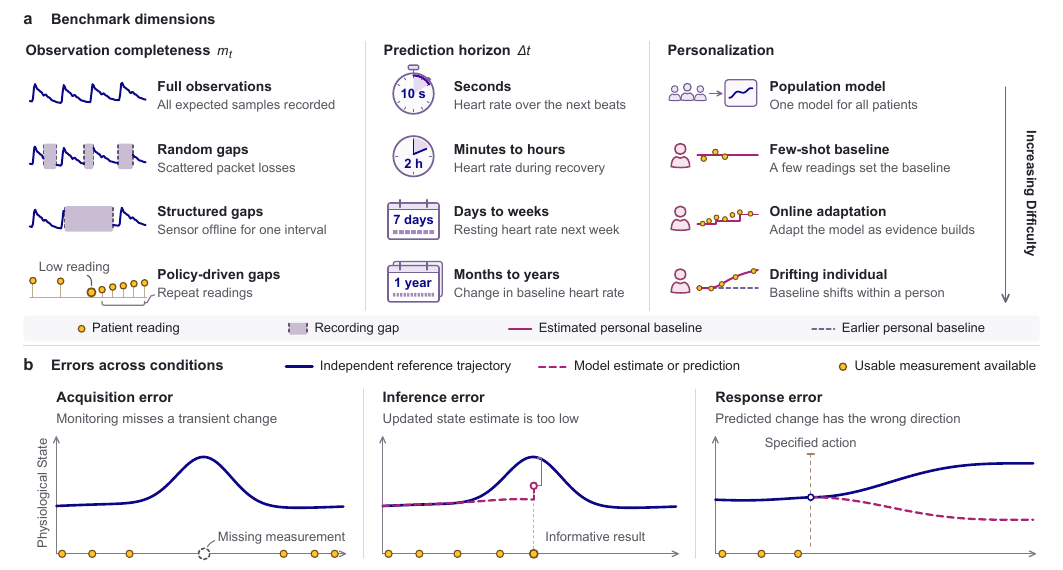}

\caption{\textbf{Proposed benchmark dimensions and error diagnostics for physiological world models. }(a) Three complementary benchmark dimensions: observation completeness, from full observations through random, structured, and policy-driven gaps; temporal prediction horizon, spanning seconds to months or years; and personalization, progressing from a population model through a few-shot baseline and online adaptation to a drifting individual. The downward arrow indicates an illustrative increase in evaluation difficulty. (b) Three distinct sources of error are illustrated using an independent reference trajectory (solid blue), model estimates or predictions (dashed magenta), and usable measurements (yellow circles). Acquisition error occurs when a transient physiological change is missed because measurements are unavailable or unreliable (the dashed circle denotes a missing measurement near the peak); inference error occurs when the updated state estimate is too low despite an informative measurement; and response error occurs when the predicted change following a specified action has the wrong direction. Evaluating these errors separately across different observation conditions, prediction horizons, and levels of personalization can reveal limitations that would otherwise be obscured by aggregate prediction accuracy.}

\label{fig:4}

\end{figure}

Existing datasets such as MIMIC-IV and VitalDB provide extensive clinical records and physiological measurements \cite{ref74,ref75,ref76,ref77}, but future datasets should also systematically document sensing decisions $a_t$, acquisition and reporting times, measurement availability $m_t$, measurement quality $q_t$, and resource constraints $r_t$. Preserving naturally occurring measurement gaps is particularly important, as artificially masking recorded measurements does not necessarily reproduce the dependence of measurement availability on physiological state \cite{ref33,ref37,ref38,ref39,ref40}. Benchmarks built from such datasets should evaluate PWMs across different patterns of measurement availability $m_t$, prediction horizons $\Delta t$, and degrees of adaptation to individual patients, while distinguishing acquisition, inference, and response errors (Fig.~\ref{fig:4}).

\FloatBarrier

\section{Conclusion}

The long-term ambition of physiological world modeling should be to anticipate physiological changes with greater reliability, without requiring increasingly intensive monitoring. Achieving this goal calls for a shift in how physiological data are collected and used: rather than relying on predetermined measurement schedules, monitoring strategies could adapt to predicted changes in an individual's physiological condition and the uncertainty surrounding those predictions. Beyond improving monitoring itself, PWMs could help identify opportunities for earlier intervention by anticipating adverse physiological changes before they are detected by existing monitoring systems. Realizing these capabilities will require closer integration of advances in machine learning, physiological modeling, and sensing technologies, which have largely developed as separate areas of research. Ultimately, PWMs could transform physiological monitoring from a means of documenting changes in an individual's condition into a foundation for anticipating those changes and informing interventions that shape their physiological trajectory.

\FloatBarrier

\section{Acknowledgements}

R.M. and G.C. acknowledge support from the iMAGiNE Consortium at The University of Texas at Austin.

ChatGPT assisted with literature searches, manuscript organization, drafting, and language refinement.

\FloatBarrier

\begingroup
\setlength{\parskip}{0pt}
\renewcommand{\small}{\fontsize{9.5}{11.5}\selectfont}

\endgroup

\end{document}